\PassOptionsToPackage{capitalise,nameinlink}{cleveref}
\PassOptionsToPackage{cleveref}{jmlrutils} 
\documentclass{colt2020-plain} 
\usepackage[T1]{fontenc}
\usepackage[utf8]{inputenc}
\usepackage{mathtools}
\usepackage{microtype}
\makeatletter
\@for\kw:=algorithm,endalgorithm,listofalgorithms,If,Else,ElseIf,For,ForAll,While,Repeat,Return,Begin\do{%
  \expandafter\let\csname\kw\endcsname\@undefined}
\makeatother
\usepackage{algorithm}
\usepackage{algpseudocode}
\usepackage{cleveref}
\crefname{lemma}{Lemma}{Lemmas}
\crefname{corollary}{Corollary}{Corollaries}
\crefname{remark}{Remark}{Remarks}
\crefname{appendixlemma}{Lemma}{Lemmas}

\definecolor{citenavy}{RGB}{0,51,102}
\definecolor{linkburgundy}{RGB}{128,0,32}
\hypersetup{
  colorlinks=true,
  linkcolor=linkburgundy,
  citecolor=citenavy,
  urlcolor=citenavy,
  pdftitle={Arm Elimination is Optimal for Linear Bandits},
  pdfsubject={Phased elimination, experimental design, and minimax expected regret},
  pdfauthor={Kun Wang}
}
\allowdisplaybreaks[1]

\newcommand{\R}{\mathbb R}
\newcommand{\E}{\mathbb E}

\newcommand{\A}{\mathcal A}
\newcommand{\B}{\mathbb B}
\newcommand{\Reg}{\operatorname{Reg}}

\DeclareMathOperator{\spann}{span}

\DeclareMathOperator{\supp}{supp}

\DeclareMathOperator*{\argmax}{arg\,max}

\title{Arm Elimination is Optimal for Linear Bandits}
\coltauthor{\Name{Kun Wang} \Email{wangkun8512@gmail.com}\\ \addr Purdue University}

\begin{document}
\maketitle

\begin{abstract}
%
We revisit fundamental stochastic linear bandits with a known, fixed, and otherwise arbitrary
compact action set in $\R^d$. We show that the textbook algorithm, phased
elimination with $G$-optimal exploration, achieves $O(d\sqrt{T})$ expected regret
with no logarithmic factor in $d$ or $T$, matching the minimax lower bound. Log-free regret was previously established for ellipsoidal action
sets by \citet{zhang2025ellipsoids}; our result shows that a standard algorithm
attains the optimal rate on every compact action set. The key modification is
the failure probability assigned to each phase: instead of using one confidence
level for the whole horizon, we let later phases fail with larger probability.
Because active sets are nested, every action played after the first estimation
failure still lies in a set whose gaps are already small. That failure can
therefore be charged at the scale of those gaps rather than at the worst-case
per-round regret. Geometrically weighted sums then bound the total cost of
failures without a union bound over phases.
\end{abstract}

\section{Introduction}

In the stochastic multi-armed bandit problem, a learner repeatedly
chooses one of $K$ arms and observes only the reward of the chosen arm.
Each arm has a fixed but unknown mean reward. The learner must balance
exploration, which helps identify promising arms, with exploitation,
which favors the arm that currently appears best. Regret measures the
cumulative loss in mean reward relative to always playing an optimal
arm. For rewards in $[0,1]$ and $2\leq K\leq T$, the minimax expected
regret over $T$ rounds is $\Theta(\sqrt{KT})$~\citep{lattimore2020bandit}.

The dependence on $K$ reflects the fact that, in the worst case,
observing one arm reveals nothing about the others. In stochastic
linear bandits, each action $a\in\mathcal{A}\subseteq\mathbb{R}^d$
has mean reward $\langle a,\theta\rangle$ for a shared unknown
parameter $\theta\in\mathbb{R}^d$. A single observation can therefore
inform the learner about many actions. People already introduce several algorithms to tackle it. LinUCB (\cite{pmlr-v15-chu11a}) and OFUL (\cite{abbasi2011improved}) both use the
principle of optimism under uncertainty. LinUCB adds an uncertainty
bonus to each action's estimated mean reward and selects the action
with the highest resulting score~\citep{pmlr-v15-chu11a}. OFUL
constructs a confidence ellipsoid for $\theta$ and jointly maximizes
$\langle a,\theta'\rangle$ over actions $a\in\mathcal{A}$ and parameters
$\theta'$ in the ellipsoid~\citep{abbasi2011improved}. Another well-known approach
is phased elimination with $G$-optimal exploration
\citep[Algorithm~12]{lattimore2020bandit}. In each phase, the learner
samples a carefully chosen subset of the active actions to estimate
the mean rewards of all active actions, then eliminates those whose
estimated gaps exceed a threshold.


For $T\geq d^2$, any policy can incur $\Omega(d\sqrt{T})$ expected
regret on the Euclidean unit ball~\citep{lattimore2020bandit}.
Classical regret bounds for linear bandits match this lower bound
up to logarithmic factors~\citep{abbasi2011improved}. In particular,
the standard analysis of phased elimination with $G$-optimal exploration
gives an $O(d\sqrt{T\log T})$ bound for infinite action sets
\citep{lattimore2020bandit}. When the available
actions vary over time, the extra factor of $\sqrt{\log T}$ is
unavoidable in the worst case for sufficiently large
$T$~\citep{pmlr-v99-li19b}. A longstanding question is whether a
single policy can achieve $O(d\sqrt{T})$ expected regret uniformly
over all \emph{fixed} compact action sets in the unit ball.

\citet{zhang2025ellipsoids} partially resolved this question for known ellipsoids,
including translated ellipsoids, with their E2TC algorithm. In this work, we show
that phased elimination with $G$-optimal exploration achieves the
log-free rate for \emph{every fixed compact action set} in the unit
ball. Specifically, given the horizon $T$ and a nonempty compact set
$\mathcal{A}\subseteq\mathbb{B}_2^d$, \cref{alg:unified} satisfies
\[
    \mathbb{E}[\mathrm{Reg}_T] \leq 288\,d\sqrt{T}
\]
for all $d,T\geq 1$ and every $\theta\in\mathbb{B}_2^d$ under
conditionally $1$-sub-Gaussian noise. This bound is minimax optimal
over the class of fixed compact action sets for $T\geq d^2$. With small modifications, the same algorithm yields two further results. In summary, our contributions in this work are threefold:
\begin{itemize}
    \item \textbf{Log-free expected regret.} A standard elimination algorithm achieves the exact minimax rate over the class of fixed compact action sets.
    \item \textbf{Sharp high-probability regret.} Matching upper and lower bounds characterize the minimax high-probability regret, including its dependence on the confidence parameter.
    \item \textbf{Limited adaptivity.} Both guarantees remain achievable with only \(O(\log\log T)\) predetermined phases.
\end{itemize}

\paragraph{Organization.}
\Cref{sec:related-work} discusses related work, and \cref{sec:model} introduces
the setting and states our main results. \Cref{sec:principle} explains how we
calibrate confidence to the cost of failure, and \cref{sec:unified-algorithm}
presents the learning algorithm. \Cref{sec:regret-analysis} proves the regret
bounds, both in expectation and with high probability, and \cref{subsec:hp-converse} gives the matching
high-probability lower bound. \Cref{sec:fewer-phases} reduces the number of phases
to $O(\log\log T)$. \Cref{sec:conclusion}
concludes with future directions.

\section{Related Work}
\label{sec:related-work}

\paragraph{Regret bounds for linear bandits.}
Linear bandit has been widely studied by the community \citep{abbasi2011improved,pmlr-v15-chu11a,soare2014best,amani2019linear,hao2020adaptive,lattimore2020bandit,9594856,hanneke2024complete,hanneke2026completecharacterizationlearnabilityadversarial}.
For $T\geq d^2$, the minimax regret on the Euclidean unit ball is
$\Omega(d\sqrt{T})$ \citep[Theorem~24.2]{lattimore2020bandit}.
In the more general setting of time-varying action sets,
\citet{abbasi2011improved} establish a high-probability regret bound
for OFUL that matches this rate up to logarithmic factors. However, in the time-varying action set setting, there is a $\Omega\!\left(d\sqrt{T\log T}\right)$ lower bound derived by \cite{pmlr-v99-li19b}.
For known ellipsoids, including translated ellipsoids,
\citet{zhang2025ellipsoids} establish log-free regret bounds and local
asymptotic minimax optimality for their E2TC policy.
In the Bayesian setting, \citet[Proposition~3]{gouverneur2024chained}
state an $O(d\sqrt{T})$ regret bound for two-step Thompson sampling
on subsets of the unit ball under a smoothness assumption on the
reward process.

\paragraph{Phased elimination and experimental design.}
In stochastic multi-armed bandits, \citet{auer2010ucb} use the horizon
and the target accuracy of each phase to determine how often to sample
each surviving arm. In linear bandits, a $G$-optimal design controls
prediction uncertainty over the entire active set and can be obtained
by maximizing the determinant of the information matrix on the active
span \citep{kiefer1960equivalence}. \citet{wagenmaker2021design}
derive regret bounds that depend on the Gaussian width of the action
set. For finite action sets, \citet{yu2025batched} combine elimination
with regularized $G$-optimal design to achieve near-optimal regret in
$O(\log\log T)$ batches.

\paragraph{Phase-dependent confidence.}
In multi-armed bandits, adapting the confidence level to the horizon and
the current accuracy already appears before~\citep{audibert2009minimax,auer2010ucb}. For linear contextual
bandits with finite, time-varying action sets, \citet{pmlr-v99-li19b} use this strategy and match their lower bound up to iterated logarithmic factors. We apply the same principle to phased elimination with $G$-optimal
exploration~\citep[Algorithm~12]{lattimore2020bandit}, keeping its
elimination rule and changing its confidence schedule. Because the action
set is fixed, the active sets are nested, and the first failure can be
charged at the scale of the gaps already attained. This removes logarithmic factors entirely in
the linear bandit setting.


\section{Setting and Main Results}
\label{sec:model}

Let \(d,T\ge 1\) be integers, and let \(\B_2^d=\{a\in\R^d:\|a\|_2\le 1\}\)
denote the closed unit ball. The learner is given the horizon \(T\) and a
nonempty compact action set \(\A\subseteq\B_2^d\), which stays fixed
throughout the interaction. The mean rewards are determined by an unknown
parameter \(\theta\in\B_2^d\). In each round \(t=1,\dots,T\), the learner
selects an action \(x_t\in\A\) and observes $Y_t=\langle x_t,\theta\rangle+\eta_t$. Let \(\mathcal F_{t-1}\) be the \(\sigma\)-algebra generated by the actions,
observations, and internal randomization of the learner up to the end of
round \(t-1\). We assume that the noise is conditionally \(1\)-sub-Gaussian:
\(\E[\exp(\lambda\eta_t)\mid\mathcal F_{t-1},x_t]\le\exp(\lambda^2/2)\)
for all \(\lambda\in\R\).
In particular, \(\E[\eta_t\mid\mathcal F_{t-1},x_t]=0\).  Since \(\A\) is compact, an optimal action
\(a^\star\in\argmax_{a\in\A}\langle a,\theta\rangle\) exists. The gap of an
action and the cumulative pseudo-regret are
\[
  \Delta(a)=\langle a^\star-a,\theta\rangle,
  \qquad
  \Reg_T=\sum_{t=1}^T\Delta(x_t).
\]
All expectations are taken over both the observation noise and
the learner's internal randomization. Our main result is the following.



\begin{theorem}[Minimax-optimal regret]
\label{thm:main}
Let $d,T\geq 1$ be integers.
For every nonempty compact action set
$\mathcal{A}\subseteq B_2^d$ and every $\theta\in B_2^d$, \cref{alg:unified} satisfies the following guarantees.

\begin{enumerate}
    \item \textbf{Expected regret.}
    $\mathbb{E}[\mathrm{Reg}_T]
        \leq 288d\sqrt{T}$.

    \item \textbf{High-probability regret.}
    For every $\delta\in(0,1)$, 
    \[
        \mathbb{P}\left(
        \mathrm{Reg}_T
        \leq 160\sqrt{
        dT\left(d+\ln\frac{1}{\delta}\right)}
        \right)
        \geq 1-\delta.
    \]
\end{enumerate}
Both bounds are minimax optimal over the class
of compact action sets.
\end{theorem}

\begin{theorem}[Fewer Phases]
\label{thm:fewer-batches}
Under the same assumptions, \cref{alg:batched} with $\alpha=1$
and with $\alpha=\delta$ retains the respective regret rates of \cref{alg:unified}
with $O(\log\log T)$ phases.
In particular, $\alpha=1$ achieves expected regret $O(d\sqrt T)$,
and $\alpha=\delta$ achieves regret
$O(\sqrt{dT(d+\ln(1/\delta))})$ with probability at least $1-\delta$.
\end{theorem}

\section{High-level Principle: Confidence Calibrated to Failure Cost}
\label{sec:principle}

We illustrate the main idea through expected regret; the high-probability
regret follows from a minor modification of the same argument. Let \(L\ge 0\) be a phase index, whose value will be chosen later. Define \(S_0=\mathcal A\) and \(\varepsilon_\ell=2^{-\ell}\). Phase \(\ell\) samples only actions in \(S_\ell\), computes an estimate \(\widehat\theta_\ell\), and defines
\[
S_{\ell+1}
=
\left\{
a\in S_\ell:
\max_{b\in S_\ell}
\langle b-a,\widehat\theta_\ell\rangle
\le 2\varepsilon_\ell
\right\}.
\]
The sampling and estimation method will be specified in the next section.  Define a successful phase as one satisfying \(\sup_{a\in S_\ell}
\left|\langle a,\widehat\theta_\ell-\theta\rangle\right|
\le \varepsilon_\ell.
\)
The two facts needed for the intuition: successful phases keep an optimal action and halve the surviving gaps; nested active sets preserve the resulting gap bound even after a later failure. 

Now we analyze the regret decomposition for phase elimination algorithm before choosing the confidence levels. Define \(\delta_\ell\) to be an upper bound on the phase’s conditional failure probability and \(m_\ell\) to be the sample count on phase $\ell$. Then we have:
\[
\mathbb E[\operatorname{Reg}_T]
\lesssim
\underbrace{\sum_{\ell=0}^{L}
m_\ell\varepsilon_\ell}_{\text{exploration}}
+
\underbrace{T\sum_{\ell=0}^{L}
\delta_\ell\varepsilon_\ell}_{\text{first failure}}
+
\underbrace{T\varepsilon_L}_{\text{final exploitation}}.
\]

We further simplify it for one step: by concentration inequality of $G$-optimal design (See \cref{lem:prediction}), we have $m_{\ell}\lesssim \frac{d}{\varepsilon^2_{\ell}}(d+\ln\frac{1}{\delta_\ell})$, thus the above inequality could be further relaxed to:

\[
\mathbb E[\operatorname{Reg}_T]
\lesssim
\underbrace{\sum_{\ell=0}^{L}
\frac{d}{\varepsilon_{\ell}}(d+\ln\frac{1}{\delta_\ell})}_{\text{exploration}}
+
\underbrace{T\sum_{\ell=0}^{L}
\delta_\ell\varepsilon_\ell}_{\text{first failure}}
+
\underbrace{T\varepsilon_L}_{\text{final exploitation}}.
\]

Therefore, our objective is to control the worst case of the above formulation. More specifically, we need to choose the value of $\delta_{\ell}$ to make the worst case of the first two term to be small. Hopefully, if we can bound the first two terms by  $\lesssim\frac{d^2}{\varepsilon_L}+T\varepsilon_L$, then $\mathbb E[\operatorname{Reg}_T]\lesssim\frac{d^2}{\varepsilon_L}+T\varepsilon_L$. By choosing appropriate value for $\varepsilon_L$, we will have $\mathbb E[\operatorname{Reg}_T]\lesssim d\sqrt{T}$.

Here comes with our key observation: it is enough to achieve this goal by calibrating confidence $\delta_{\ell}$ to
the cost of an estimation failure. For a phase $\ell$, if all earlier estimates succeed,
every action in $S_\ell$ has gap $O(\varepsilon_\ell)$. Because active
sets only shrink, the regret from the first failing phase $\ell$
onward is at most $O(T\varepsilon_\ell)$, even if an optimal action
is eliminated. We can therefore demand strong confidence early,
when mistakes are costly, and allow larger failure probabilities
later. Specifically, our chosen value for $\delta_{\ell}$ is
$\delta_\ell=\frac12(\varepsilon_L/\varepsilon_\ell)^2$. In this way, $\ln \frac{1}{\delta_{\ell}}=O(L-\ell+1)$ depends on the distance from the final phase, rather than directly on the horizon. Consequently, the exploration term sum to
$O(d^2/\varepsilon_L)$, without a factor depending on the number of
phases. Balancing this exploration cost with the
$O(T\varepsilon_L)$ failure and exploitation costs gives
$\varepsilon_L\asymp d/\sqrt{T}$ and hence $O(d\sqrt{T})$
expected regret for nontrivial range $T\gtrsim d^2$.

\section{Unified Phased Elimination Algorithm}
\label{sec:unified-algorithm}
In this section, we present a unified algorithm that attains either the expected or the high-probability regret guarantee, depending on the choice of a single parameter $\alpha$.

\begin{algorithm}[t]
\caption{Phased Elimination with $G$-Optimal Exploration}
\label{alg:unified}
\begin{algorithmic}[1]
\Require Dimension $d$, horizon $T$, nonempty compact action set
$\mathcal{A}\subseteq B_2^d$, and parameter $\alpha\in(0,1]$: $\alpha=1$ for expected regret, $\alpha=\delta$ for regret with probability at least $1-\delta$.

\State $D \gets d\bigl(d+\ln(1/\alpha)\bigr)$

\If{$T<64D$}
    \State Play a fixed action $a_0\in\mathcal{A}$
    for all $T$ rounds and terminate.
\EndIf

\State $S_0 \gets \mathcal{A}$,
$L \gets \left\lfloor\log_4\bigl(T/(64D)\bigr)\right\rfloor$

\For{$\ell=0,1,\ldots,L$}
    \State $\displaystyle
    \varepsilon_\ell \gets 2^{-\ell}, \qquad
    \delta_\ell \gets \frac{\alpha}{2}4^{\ell-L}, \qquad
    m_\ell \gets \frac{16d}{\varepsilon_\ell^2}
    \left(d+\ln\frac{1}{\delta_\ell}\right)$

    \If{$\dim(\operatorname{span}(S_\ell))=0$}
        \State Play $0$ for all remaining rounds and terminate.
    \EndIf

    \State Compute a $G$-optimal design $\pi_\ell$ for $S_\ell$
    satisfying~\cref{eq:g-optimal}.

    \State Play each $a\in\operatorname{supp}(\pi_\ell)$ exactly
    $\lceil m_\ell\pi_\ell(a)\rceil$ times.
    \State Let $\mathcal{T}_\ell$ denote the set of rounds
    in this phase.

    \State $\displaystyle
    V_\ell \gets \sum_{t\in\mathcal{T}_\ell}x_tx_t^\top,
    \qquad
    \widehat{\theta}_\ell \gets V_\ell^\dagger
    \sum_{t\in\mathcal{T}_\ell}x_tY_t$

    \State $\displaystyle
    S_{\ell+1}\gets
    \left\{a\in S_\ell:
    \max_{b\in S_\ell}
    \langle b-a,\widehat{\theta}_\ell\rangle
    \leq 2\varepsilon_\ell
    \right\}$
\EndFor

\State Play an action
$\widehat{a}_L\in
\operatorname*{arg\,max}_{a\in S_L}
\langle a,\widehat{\theta}_L\rangle$
for all remaining rounds.

\end{algorithmic}
\end{algorithm}







\subsection{Preliminary: $G$-optimal design}

For a symmetric positive semidefinite matrix \(M\), we write \(M^{\dagger}\)
for its Moore--Penrose pseudoinverse: it inverts \(M\) on the range of
\(M\) and vanishes on the orthogonal complement of that range. Let \(S\subseteq\B_2^d\) be nonempty and compact, and let
\(H=\spann(S)\) have dimension \(r\ge1\). For a probability distribution
\(\pi\) on \(S\) with finite support, define
\(M(\pi)=\sum_{a\in\supp(\pi)}\pi(a)\,aa^{\top}\). We call \(\pi\) a
\emph{G-optimal design} for \(S\) if
\begin{equation}
  \supp(\pi)\ \text{spans}\ H,\qquad
  |\supp(\pi)|\le\frac{r(r+1)}{2},\qquad
  \max_{a\in S}a^{\top}M(\pi)^{\dagger}a\le r.
  \label{eq:g-optimal}
\end{equation}
By the Kiefer--Wolfowitz theorem (\cref{lem:design} in Appendix), applied in an orthonormal basis of
\(H\), such a design exists, and \(r\) is the smallest possible value of
the maximum in \cref{eq:g-optimal}. We fix, once and for all, a
rule that assigns a $G$-optimal design to every such set \(S\).

\subsection{The full algorithm}

The algorithm proceeds in phases and takes a parameter \(\alpha\in(0,1]\): we set \(\alpha=1\) for the expected-regret guarantee and \(\alpha=\delta\) for the guarantee with probability at least \(1-\delta\). Let \(D=d\bigl(d+\ln(1/\alpha)\bigr)\), so that \(D=d^2\) when \(\alpha=1\). First, we handle small horizons. If \(T<64D\), the policy plays a fixed action \(a_0\in\A\) in all \(T\) rounds. Otherwise, let $L=\Big\lfloor\log_4\frac{T}{64D}\Big\rfloor$ be the index of the last elimination phase. For \(\ell=0,1,\ldots,L\), define
\begin{equation}
  \varepsilon_\ell=2^{-\ell},\qquad
  \delta_\ell=\tfrac{\alpha}{2}\,4^{\ell-L},\qquad
  m_\ell=\frac{16d}{\varepsilon_\ell^{2}}\Big(d+\ln\frac{1}{\delta_\ell}\Big).
  \label{eq:phase-budgets}
\end{equation}
Phase \(\ell\) targets accuracy \(\varepsilon_\ell\) on its active set and
is allowed to fail with probability at most \(\delta_\ell\); \(m_\ell\) is
its sample budget before rounding. This budget is exactly what $G$-optimal exploration requires (\cref{lem:prediction}): since the active set spans a subspace
of dimension at most \(d\), a phase with \(m_\ell\) samples satisfies
\(\sup_{a\in S_\ell}|\langle a,\widehat\theta_\ell-\theta\rangle|\le\varepsilon_\ell\)
with conditional probability at least \(1-\delta_\ell\).


We now describe how each phase operates. Set \(S_0=\A\). Phase \(\ell\in\{0,\ldots,L\}\) receives an active set
\(S_\ell\subseteq\A\). Let \(H_\ell=\spann(S_\ell)\) and
\(r_\ell=\dim H_\ell\). If rank \(r_\ell=0\), then \(S_\ell=\{0\}\); the policy
plays \(0\) in all remaining rounds and stops. Otherwise, phase \(\ell\)
occupies a block \(\mathcal T_\ell\) of consecutive rounds with first
round \(\tau_\ell\), and consists of four steps.
\begin{enumerate}
  \item \emph{Design.} Let \(\pi_\ell\) be the $G$-optimal design for
  \(S_\ell\) given by the fixed rule above.
  \item \emph{Sampling.} Play each \(a\in\supp(\pi_\ell)\) exactly
  \(n_\ell(a)=\lceil m_\ell\pi_\ell(a)\rceil\) times, in an order
  determined by \(S_\ell\) alone. Thus
  \(|\mathcal T_\ell|=\sum_{a\in\supp(\pi_\ell)}n_\ell(a)\).
  \item \emph{Estimation.} Using only the observations from this phase,
  compute
  \[
    V_\ell=\sum_{t\in\mathcal T_\ell}x_tx_t^{\top},
    \qquad
    \widehat\theta_\ell=V_\ell^{\dagger}\sum_{t\in\mathcal T_\ell}x_tY_t.
  \]
  \item \emph{Elimination.} Define the empirical gap
  \(\widehat\Delta_\ell(a)=\max_{b\in S_\ell}\langle b-a,\widehat\theta_\ell\rangle\)
  for \(a\in S_\ell\), and retain the actions whose empirical gap is at
  most \(2\varepsilon_\ell\):
  \begin{equation}
    S_{\ell+1}=\bigl\{a\in S_\ell:\widehat\Delta_\ell(a)\le2\varepsilon_\ell\bigr\}.
    \label{eq:elimination}
  \end{equation}
\end{enumerate}
If all \(L+1\) phases are completed, the policy plays, in every remaining
round, a maximizer of \(a\mapsto\langle a,\widehat\theta_L\rangle\) over
\(S_L\), selected by a fixed tie-breaking rule. This action has empirical
gap zero and therefore belongs to \(S_{L+1}\). The pseudocode is presented in \cref{alg:unified}.

\section{Minimax-Optimal Regret Guarantees}
\label{sec:regret-analysis}


We prove both guarantees together, keeping $\alpha\in(0,1]$ general until
the final step. Recall that $D=d\bigl(d+\ln(1/\alpha)\bigr)\geq d^2$.
At the beginning, we handle the corner small horizon case: Since $\Delta(a)\leq 2$ for every
$a\in\mathcal A$, the case $T<64D$ follows immediately from
$\mathrm{Reg}_T\leq 2T<16\sqrt{DT}$. Throughout the remainder of
the proof, assume $T\geq 64D$ and recall that
\[
    L=\left\lfloor\log_4\frac{T}{64D}\right\rfloor,
    \qquad
    \varepsilon_\ell=2^{-\ell},
    \qquad
    \delta_\ell=\frac{\alpha}{2}4^{\ell-L},
    \qquad
    m_\ell=\frac{16d}{\varepsilon_\ell^2}
    \left(d+\ln\frac1{\delta_\ell}\right).
\]

\paragraph{First: feasibility of the sampling budget.}
By \cref{lem:design}, rounding introduces at most $d^2$ additional samples
per phase. Define $\overline N_\ell:=m_\ell+d^2$ as a deterministic
upper bound on $|\mathcal T_\ell|$. Writing $j=L-\ell$ and using
$\ln(1/\delta_\ell)=\ln(1/\alpha)+(2j+1)\ln 2$, $\ln 2\leq 3/4$, and $d\leq d^2\leq D$, we obtain
\begin{equation}
    \overline N_\ell
    =16\cdot4^\ell\bigl(D+d(2j+1)\ln 2\bigr)+d^2
    \leq D4^\ell(29+24j)
    \leq 32D4^\ell(j+1).
    \label{eq:phase-length}
\end{equation}
Consequently, reindexing by $j=L-\ell$ gives
\begin{equation}
    \sum_{\ell=0}^L\overline N_\ell
    \leq 32D4^L\sum_{j=0}^\infty(j+1)4^{-j}
    =\frac{512}{9}D4^L
    \leq 64D4^L
    \leq T,
    \label{eq:budget}
\end{equation}
where we used $\sum_{j\geq0}(j+1)q^j=(1-q)^{-2}$ for $0\leq q<1$
and the definition of $L$. Thus, all phases fit within the horizon.

\paragraph{Second: successful phases reduce the surviving gaps.}
Let us say a phase successful means $\sup_{a\in S_\ell}
        |\langle a,\widehat\theta_\ell-\theta\rangle|
        \leq\varepsilon_\ell$. Our goal in second step is to establish two properties.  First, the prescribed sampling budget ensures that each phase $\ell$ succeeds with high probability. Second, whenever
all preceding phases succeed, the active set $S_\ell$ contains
an optimal action $a^\star$ and every action in $S_\ell$ has gap
$O(\varepsilon_\ell)$. The latter property is crucial for our
analysis, as it controls the regret incurred from phase $\ell$
onward even if the estimate in that phase fails.

For each executed estimation phase $\ell$, let
$\mathcal G_\ell=\mathcal F_{\tau_\ell-1}$ denote the history at
its beginning and define the success event
\[
    E_\ell:=
    \left\{
        \sup_{a\in S_\ell}
        |\langle a,\widehat\theta_\ell-\theta\rangle|
        \leq\varepsilon_\ell
    \right\}.
\]
Conditional on $\mathcal G_\ell$, the entire sampling allocation
and order are fixed, and $\widehat\theta_\ell$ uses only observations
from phase $\ell$. Since $r_\ell\leq d$, \cref{lem:prediction} and the definition
of $m_\ell$ give
\[
    \frac{16r_\ell}{m_\ell}
    \left(r_\ell+\ln\frac1{\delta_\ell}\right)
    \leq
    \frac{16d}{m_\ell}
    \left(d+\ln\frac1{\delta_\ell}\right)
    =\varepsilon_\ell^2.
\]
Hence $\mathbb P(E_\ell^c\mid\mathcal G_\ell)\leq\delta_\ell$.

Suppose that $a^\star\in S_\ell$ and $E_\ell$ holds. Since $
        |\langle a_1-a_2,\widehat\theta_\ell-\theta\rangle|
        \leq2\varepsilon_\ell\;\forall a_1,a_2\in S_{\ell}$, we have
$|\widehat\Delta_\ell(a)-\Delta(a)|\leq2\varepsilon_\ell$
for every $a\in S_\ell$. In particular,
$\widehat\Delta_\ell(a^\star)\leq2\varepsilon_\ell$, so
$a^\star\in S_{\ell+1}$. Moreover, every $a\in S_{\ell+1}$ satisfies
\[
    \Delta(a)
    \leq\widehat\Delta_\ell(a)+2\varepsilon_\ell
    \leq4\varepsilon_\ell.
\]
By induction, whenever all preceding phases succeed and $S_\ell$
is reached,
\begin{equation}
    a^\star\in S_\ell,
    \qquad
    \max_{a\in S_\ell}\Delta(a)
    \leq8\varepsilon_\ell.
    \label{eq:active-gap}
\end{equation}
Indeed, the initial gaps are at most $2$, and for $\ell\geq1$
we have $4\varepsilon_{\ell-1}=8\varepsilon_\ell$.

\paragraph{Third: charging the first estimation failure.}
Let $J$ be the first phase whose estimate fails, with $J=\infty$
if all executed estimates succeed. Since
$B_\ell:=\bigcap_{k<\ell}E_k$ is $\mathcal G_\ell$-measurable,
the tower property yields
\begin{equation}
    \mathbb P(J=\ell)
    =\mathbb E\!\left[
        \mathbf 1_{B_\ell}
        \mathbb P(E_\ell^c\mid\mathcal G_\ell)
    \right]
    \leq\delta_\ell.
    \label{eq:first-failure}
\end{equation}

On the event $\{J=j\}$ for some $j\leq L$, all preceding phases
succeed, so every action in $S_j$ has gap at most
$8\varepsilon_j$ by \cref{eq:active-gap}. Since the active sets
are nested, every action played from phase $j$ onward belongs
to $S_j$, even if an optimal action is subsequently eliminated.
Therefore,
\[
    \mathrm{Reg}_T
    \leq
    8\sum_{\ell<j}\overline N_\ell\varepsilon_\ell
    +8T\varepsilon_j.
\]
On the event $\{J=\infty\}$, every exploration phase satisfies
\cref{eq:active-gap}. Furthermore, the final empirical maximizer
$\widehat a_L$ has $\widehat\Delta_L(\widehat a_L)=0$ and hence
$\Delta(\widehat a_L)\leq2\varepsilon_L$. If the algorithm
terminates earlier at rank zero, the remaining action is optimal
and incurs zero regret. Combining both cases gives the pathwise
bound
\begin{equation}
    \mathrm{Reg}_T
    \leq
    8\sum_{\ell=0}^L\overline N_\ell\varepsilon_\ell
    +8T\sum_{\ell=0}^L
    \varepsilon_\ell\mathbf 1_{\{J=\ell\}}
    +2T\varepsilon_L.
    \label{eq:pathwise-regret}
\end{equation}
Taking expectations and applying \cref{eq:first-failure}, we obtain
\begin{equation}
    \mathbb E[\mathrm{Reg}_T]
    \leq
    \underbrace{
        8\sum_{\ell=0}^L\overline N_\ell\varepsilon_\ell
    }_{\text{exploration}}
    +
    \underbrace{
        8T\sum_{\ell=0}^L\delta_\ell\varepsilon_\ell
    }_{\text{first failure}}
    +
    \underbrace{2T\varepsilon_L}_{\text{exploitation}}.
    \label{eq:regret-decomposition}
\end{equation}

\paragraph{Final step: evaluating the regret decomposition.}
By the choice of $\delta_\ell$, the contribution of estimation
failures satisfies
\begin{equation}
    \sum_{\ell=0}^L\delta_\ell\varepsilon_\ell
    =\frac{\alpha\varepsilon_L}{2}
    \sum_{j=0}^L2^{-j}
    \leq\varepsilon_L.
    \label{eq:failure-sum}
\end{equation}
For exploration, applying \cref{eq:phase-length} and reindexing
by $j=L-\ell$ yields
\begin{equation}
    \sum_{\ell=0}^L\overline N_\ell\varepsilon_\ell
    \leq32D2^L\sum_{j=0}^L(j+1)2^{-j}
    \leq128D2^L
    =\frac{128D}{\varepsilon_L},
    \label{eq:exploration-sum}
\end{equation}
where we used $\sum_{j\geq0}(j+1)2^{-j}=4$. Substituting
\cref{eq:failure-sum,eq:exploration-sum} into
\cref{eq:regret-decomposition} gives
\begin{equation}
    \mathbb E[\mathrm{Reg}_T]
    \leq
    \frac{1024D}{\varepsilon_L}
    +10T\varepsilon_L.
    \label{eq:regret-balance}
\end{equation}
Finally, the definition of $L$ implies
$64D4^L\leq T<256D4^L$, or equivalently,
$8\sqrt{D/T}\leq\varepsilon_L<16\sqrt{D/T}$.

For the expected regret, set $\alpha=1$, so that $D=d^2$. Then
\cref{eq:regret-balance} gives
\[
    \mathbb E[\mathrm{Reg}_T]
    \leq128d\sqrt T+160d\sqrt T
    =288d\sqrt T.
\]

For the high-probability regret, set $\alpha=\delta$. By
\cref{eq:first-failure}, some executed phase fails with probability at most
\[
    \sum_{\ell=0}^L\delta_\ell
    =\frac{\delta}{2}\sum_{j=0}^L4^{-j}
    \leq\frac{2\delta}{3}.
\]
Otherwise $J=\infty$, so the failure term in
\cref{eq:pathwise-regret} vanishes. Hence, by
\cref{eq:exploration-sum}, with probability at least $1-\delta$,
\[
    \mathrm{Reg}_T
    \leq\frac{1024D}{\varepsilon_L}+2T\varepsilon_L
    \leq128\sqrt{DT}+32\sqrt{DT}
    =160\sqrt{dT\left(d+\ln\frac1\delta\right)}.
\]
Together with the small-horizon case, this completes the proof
of \cref{thm:main}. \hfill\BlackBox

\section{Matching High-probability Lower Bound}
\label{subsec:hp-converse}

Both terms in the upper bound are necessary, even for fully adaptive
policies that observe each reward before choosing the next action. The
proof uses one action set and two tests, one for each term. The hard
parameter depends on $d,T,\delta$ and the policy.

\begin{theorem}[Worst-case High-probability lower bound]
\label{thm:hp-converse}
Let $\mathcal A=\{\pm1/\sqrt d\}^d$ and let the noises be
independent standard Gaussians. Let $d\ge1$, $0<\delta\le1/8$, and
$D=d\bigl(d+\ln(1/\delta)\bigr)$. For every $T\ge D$ and every policy,
there exists $\theta\in\mathbb B_2^d$ for which
\[
 \mathbb P_\theta\!\left(
 \operatorname{Reg}_T\ge\frac1{16}\sqrt{DT}
 \right)>\delta .
\]
\end{theorem}

\begin{proof}
Write $P_\theta$ for the law of the full interaction, including
the learner's random seed. For any two parameters $\theta,\theta'$, the
conditional action kernels are the same, so the chain rule gives
\begin{equation}
\label{eq:hp-kl}
 \mathrm{KL}(P_\theta\Vert P_{\theta'})
 =\frac12\mathbb E_\theta
 \sum_{t=1}^T\langle x_t,\theta-\theta'\rangle^2 .
\end{equation}

First, we prove lower bound for dimension $d$, $\operatorname{Reg}_T
 \ge \frac18 d\sqrt T$. Set $\kappa=d/(2\sqrt T)$, which is at most $1/2$ since $T\ge D\ge d^2$. For $v,v'\in\mathcal A$
differing in one coordinate, the absolute difference of the means
is $2\kappa/d$ for every action. Thus
$\mathrm{KL}(P_{\kappa v}\Vert P_{\kappa v'})=2T\kappa^2/d^2
=1/2$. By Pinsker's inequality, the total variation distance is
at most $1/2$. For each $t$ and $i$, the sign of $x_{t,i}$ is a test
for the sign of $v_i$. Pairing vectors that differ only at $i$
shows that under a uniform choice of $v$, the average error
probability is at least $(1-1/2)/2=1/4$.

Let $H$ count the pairs $(t,i)$ for which $x_{t,i}$ and $v_i$ have
different signs. Some $v$ satisfies $\mathbb E_{\kappa v}H\ge dT/4$.
Since $0\le H\le dT$, we get
$P_{\kappa v}(H\ge dT/8)\ge1/7$. On this event,
\[
 \operatorname{Reg}_T=\frac{2\kappa H}{d}
 \ge \frac18 d\sqrt T.
\]

Next, we prove the lower bound for confidence term $\delta$, $\operatorname{Reg}_T\ge \tfrac12\sqrt{d\ln(1/\delta)T}$.
Write $B=d\ln(1/\delta)$ and
$\lambda=\tfrac12\sqrt{B/T}$, which is at most $1/2$ since $T\ge D\ge B$.
A uniform $v\in\mathcal A$ satisfies $\mathbb E[vv^\top]=I_d/d$.
Averaging under the null parameter gives some $v$ with
$\mathbb E_0\sum_{t=1}^T\langle x_t,v\rangle^2\le T/d$.
Changing the sign of $v$ if necessary preserves this inequality
and gives $P_0(E)\ge1/2$ for the event
\[
 E=\left\{\sum_{t=1}^T\langle x_t,v\rangle\le0\right\}.
\]
By \cref{eq:hp-kl},
$\mathrm{KL}(P_0\Vert P_{\lambda v})\le\lambda^2T/(2d)
=\ln(1/\delta)/8$. Applying data processing to $E$ and using
$\mathrm{kl}(p,q)\ge p\ln(1/q)-\ln 2$ for binary relative entropy gives
\[
 P_{\lambda v}(E)
 \ge \tfrac14\exp\{-2\mathrm{KL}(P_0\Vert P_{\lambda v})\}
 \ge \tfrac14\delta^{1/4}>\delta .
\]
On $E$ the chosen actions have nonpositive cumulative mean reward
while $v$ earns $\lambda$ per round. Thus
$\operatorname{Reg}_T\ge\lambda T=\tfrac12\sqrt{BT}$. 

Finally, since $D=d^2+B$, $\sqrt{DT}\le\sqrt2\max\{d\sqrt T,\sqrt{BT}\}$. Choosing the test corresponding to the larger of the two terms
proves the result, since $1/7>\delta$.
\end{proof}



\section{Optimal Regret with Limited Adaptivity}
\label{sec:fewer-phases}
Each phase of \cref{alg:unified} requires solving an optimal-design problem, so running fewer phases lowers the computational cost. It also lowers the adaptivity the algorithm needs, since the policy is updated only between phases. This raises a natural question: how few phases suffice for optimal regret? We therefore reduce the number of phases in \cref{alg:unified} while keeping its regret optimal. \Cref{alg:batched} runs \cref{alg:unified} on only
$O(\log\log T)$ of its phases, each with a length fixed before play. Now, we prove \cref{thm:fewer-batches}.

\subsection{High-level Idea}
Early phases of \cref{alg:unified} cost much less than the target regret, so
we can skip most of them. Let $L$ be the index of the last phase of \cref{alg:unified}. Up to constants, phase $L-s$ uses at most
$(s+1)4^{-s}T$ samples and fails with probability at most $4^{-s}$. Suppose
that the phase run just before it is phase $L-s'$ with $s'>s$. If all earlier
estimates succeed, every action in phase $L-s$ has gap
$O(\varepsilon_{L-s'})=O(2^{s'}\varepsilon_L)$. The regret charged to phase
$L-s$, from both exploration and a first failure, is then at most a constant
times
\[
    \underbrace{(s+1)4^{-s}T}_{\text{samples and failure}}
    \cdot
    \underbrace{2^{s'}\varepsilon_L}_{\text{gap}}
    =(s+1)2^{s'-2s}\,T\varepsilon_L.
\]
Since $T\varepsilon_L=O(\sqrt{DT})$ is the target rate, we can afford
$s'\approx2s$. The distance to the last phase can thus roughly double with each
retained phase, and $O(\log L)=O(\log\log T)$ phases suffice. Exact doubling
would leave the factor $s+1$, which grows with every doubling. We therefore
use the offsets $s_j=2^j+2j-1$, for which $s_{j+1}-2s_j=3-2j$. Phase $L-s_j$
then costs $O(2^{-j}T\varepsilon_L)$, and the total is $O(T\varepsilon_L)$.

\begin{algorithm}[t]
\caption{Phased Elimination with $G$-Optimal Exploration and Fewer Phases}
\label{alg:batched}
\begin{algorithmic}[1]
\Require Dimension $d$, horizon $T$, nonempty compact action set
$\mathcal{A}\subseteq B_2^d$, and parameter $\alpha\in(0,1]$: $\alpha=1$ for expected regret, $\alpha=\delta$ for regret with probability at least $1-\delta$.

\State $D \gets d\bigl(d+\ln(1/\alpha)\bigr)$

\If{$T<64D$}
    \State Play a fixed action $a_0\in\mathcal{A}$
    for all $T$ rounds and terminate.
\EndIf

\State $S \gets \mathcal{A}$,
$L \gets \left\lfloor\log_4\bigl(T/(64D)\bigr)\right\rfloor$

\State $s_j \gets 2^j+2j-1$ for $j\ge0$,
$K \gets \max\{j\ge0: s_j\le L\}$

\For{$j=K,K-1,\ldots,0$}
    \State $\displaystyle
    \ell \gets L-s_j, \qquad
    \varepsilon_\ell \gets 2^{-\ell}, \qquad
    \delta_\ell \gets \frac{\alpha}{2}4^{\ell-L}$

    \State $\displaystyle
    m_\ell \gets \frac{16d}{\varepsilon_\ell^2}
    \left(d+\ln\frac{1}{\delta_\ell}\right), \qquad
    N_\ell \gets \lfloor m_\ell\rfloor+d^2$

    \If{$\dim(\operatorname{span}(S))=0$}
        \State Play $0$ for all remaining rounds and terminate.
    \EndIf

    \State Compute a $G$-optimal design $\pi_\ell$ for $S$
    satisfying~\cref{eq:g-optimal}.

    \State Play each $a\in\operatorname{supp}(\pi_\ell)$ exactly
    $\lceil m_\ell\pi_\ell(a)\rceil$ times.
    \State Let $\mathcal{T}_\ell$ denote the set of these rounds.

    \State Play any fixed action in $S$ for the remaining
    $N_\ell-|\mathcal{T}_\ell|$ rounds of the phase and discard
    these observations.

    \State $\displaystyle
    V_\ell \gets \sum_{t\in\mathcal{T}_\ell}x_tx_t^\top,
    \qquad
    \widehat{\theta}_\ell \gets V_\ell^\dagger
    \sum_{t\in\mathcal{T}_\ell}x_tY_t$

    \State $\displaystyle
    S\gets
    \left\{a\in S:
    \max_{b\in S}
    \langle b-a,\widehat{\theta}_\ell\rangle
    \leq 2\varepsilon_\ell
    \right\}$
\EndFor

\State Play an action
$\widehat{a}_L\in
\operatorname*{arg\,max}_{a\in S}
\langle a,\widehat{\theta}_L\rangle$
for all remaining rounds.

\end{algorithmic}
\end{algorithm}

\subsection{Proof of \texorpdfstring{\cref{thm:fewer-batches}}{the Fewer Phases Theorem}}
The proof follows the same steps as in \cref{sec:regret-analysis}, and we again
keep $\alpha\in(0,1]$ general until the final step. As before, the case $T<64D$
follows immediately from $\mathrm{Reg}_T\leq2T<16\sqrt{DT}$. Throughout the
remainder of the proof, assume $T\geq64D$ and let $L$, $\varepsilon_\ell$,
$\delta_\ell$, and $m_\ell$ be as in \cref{sec:regret-analysis}.
\Cref{alg:batched} runs only the phases
\[
    \ell_j=L-s_j,
    \qquad
    s_j=2^j+2j-1,
    \qquad
    j=K,K-1,\ldots,0,
\]
in this order. Let $S^{(j)}$ denote the active set $S$ at the start of phase
$\ell_j$.

\paragraph{First: feasibility of the sampling budget.}
By \cref{lem:design}, rounding introduces at most $d^2$ additional samples per
phase. Since $|\mathcal T_{\ell_j}|$ is an integer, it is at most
$N_{\ell_j}=\lfloor m_{\ell_j}\rfloor+d^2\leq\overline N_{\ell_j}$. Using
$L-\ell_j=s_j$, \cref{eq:phase-length,eq:budget} give
\begin{equation}
    N_{\ell_j}\leq32D4^{L-s_j}(s_j+1),
    \qquad
    \sum_{j=0}^KN_{\ell_j}\leq\sum_{\ell=0}^L\overline N_\ell\leq T.
    \label{eq:skip-length}
\end{equation}
Thus, all phases fit within the horizon. Since $2^K\leq s_K+1\leq L+1$, their
number is $K+1\leq\log_2(L+1)+1=O(\log\log T)$.

\paragraph{Second: successful phases reduce the surviving gaps.}
For each executed phase $\ell_j$, define the success event
\[
    E_j:=
    \left\{
        \sup_{a\in S^{(j)}}
        |\langle a,\widehat\theta_{\ell_j}-\theta\rangle|
        \leq\varepsilon_{\ell_j}
    \right\}.
\]
The sampling budget, the estimator, and the elimination rule of each phase are the
same as in \cref{alg:unified}. Hence, as in \cref{sec:regret-analysis}, phase
$\ell_j$ fails with conditional probability at most $\delta_{\ell_j}$. Moreover, if
$a^\star\in S^{(j)}$ and $E_j$ holds, then $a^\star$ survives phase $\ell_j$, and
every surviving action has gap at most $4\varepsilon_{\ell_j}$. By induction,
whenever all preceding phases succeed and $S^{(j)}$ is reached,
\begin{equation}
    a^\star\in S^{(j)},
    \qquad
    \max_{a\in S^{(j)}}\Delta(a)
    \leq\Gamma_j:=4\cdot2^{s_{j+1}}\varepsilon_L.
    \label{eq:skip-gap}
\end{equation}
Indeed, the initial gaps are at most $2$, and $s_{K+1}\geq L+1$ gives
$\Gamma_K\geq8$. For $j<K$, the preceding phase is $\ell_{j+1}$, and
$4\varepsilon_{\ell_{j+1}}=\Gamma_j$.

\paragraph{Third: charging the first estimation failure.}
Let $F_j$ be the event that $\ell_j$ is the first phase whose estimate fails. As in
\cref{eq:first-failure},
\begin{equation}
    \mathbb P(F_j)\leq\delta_{\ell_j}=\frac\alpha2 4^{-s_j}.
    \label{eq:skip-failure}
\end{equation}
On the event $F_j$, every action played from phase $\ell_j$ onward belongs to
$S^{(j)}$ and has gap at most $\Gamma_j$ by \cref{eq:skip-gap}. If no phase fails,
the final action has gap at most $2\varepsilon_L$, as in
\cref{sec:regret-analysis}. If the algorithm terminates earlier at rank zero, the
remaining action is optimal and incurs zero regret. Combining these cases gives
the pathwise bound
\begin{equation}
    \mathrm{Reg}_T
    \leq
    \sum_{j=0}^K\Gamma_jN_{\ell_j}
    +T\sum_{j=0}^K\Gamma_j\mathbf 1_{F_j}
    +2T\varepsilon_L.
    \label{eq:skip-charge}
\end{equation}

\paragraph{Final step: evaluating the regret decomposition.}
Since $64D4^L\leq T$, \cref{eq:skip-length,eq:skip-failure} give
$N_{\ell_j}\leq\frac T2(s_j+1)4^{-s_j}$ and
$T\delta_{\ell_j}\leq\frac T2 4^{-s_j}$. Using $s_{j+1}-2s_j=3-2j$, we obtain
\begin{equation}
    \sum_{j=0}^K\Gamma_j\bigl(N_{\ell_j}+T\delta_{\ell_j}\bigr)
    \leq2T\varepsilon_L\sum_{j=0}^K(s_j+2)2^{s_{j+1}-2s_j}
    \leq16T\varepsilon_L\sum_{j=0}^\infty(2^j+2j+1)4^{-j}
    \leq80T\varepsilon_L.
    \label{eq:skip-sum}
\end{equation}
Recall also that $\varepsilon_L<16\sqrt{D/T}$.

For the expected regret, set $\alpha=1$, so that $D=d^2$. Taking expectations in
\cref{eq:skip-charge} and applying \cref{eq:skip-failure,eq:skip-sum} gives
\[
    \mathbb E[\mathrm{Reg}_T]
    \leq82T\varepsilon_L
    \leq1312d\sqrt T.
\]

For the high-probability regret, set $\alpha=\delta$. By \cref{eq:skip-failure},
some executed phase fails with probability at most
$\sum_{j=0}^K\delta_{\ell_j}\leq2\delta/3$. Otherwise, the failure term in
\cref{eq:skip-charge} vanishes. Hence, by \cref{eq:skip-sum}, with probability at
least $1-\delta$,
\[
    \mathrm{Reg}_T
    \leq82T\varepsilon_L
    \leq1312\sqrt{dT\left(d+\ln\frac1\delta\right)}.
\]
Together with the small-horizon case, this completes the proof
of \cref{thm:fewer-batches}. \hfill\BlackBox


\section{Conclusion and Future Directions}
\label{sec:conclusion}

We show that phased elimination with $G$-optimal exploration is minimax
optimal, up to constants, over arbitrary fixed compact action sets. The key principle is
to calibrate each phase's confidence level to the cost of an estimation
failure. We show a unified algorithm achieves
$O(d\sqrt T)$ expected regret, and
$O\bigl(\sqrt{dT(d+\ln(1/\delta))}\bigr)$ regret with probability at least
$1-\delta$. Our lower bound shows that the high-probability
rate is also optimal in its dependence on $\delta$. Finally, a variant that runs only
$O(\log\log T)$ phases keeps both rates.

 A natural question for
future work is whether the same log-free guarantees can be achieved by an
anytime algorithm without restarts, such as a LinUCB-style algorithm. Another is
whether they can be achieved by an algorithm based on
Follow-the-Regularized-Leader (FTRL). Those questions will deepen our understanding of well-known algorithms.

\paragraph{AI Disclosure}
The main intuition underlying the proof emerged through the author's random discussions with ChatGPT 6 Astra. The author subsequently rewrote the proof and refined the exposition for clarity with Claude and ChatGPT. The author takes responsibility for the correctness of whole proof.

\bibliography{ref}

\newpage
\appendix
\crefalias{section}{appendix} 
\section{$G$-Optimal Design and Uniform Prediction Error}
\label{sec:design}

We separate estimation into two steps: choose a design that controls
prediction uncertainty over the entire active set, then bound the
estimation error under that design. We use the standard optimal-design
and covering arguments of \citet{lattimore2020bandit}.
For a positive-semidefinite matrix \(M\), \(M^\dagger\) denotes its
Moore--Penrose inverse: the ordinary inverse on its range and zero on
its orthogonal complement. This lets us work on the current active
span, even when it is lower-dimensional.

\begin{lemma}[Rounded \(G\)-optimal design]
\label{lem:design}
Let \(S\subseteq\B_2^d\) be nonempty and compact, with
\(H=\spann(S)\) of dimension \(r\ge1\). There is a probability
distribution \(\pi\), supported on at most \(2d^2\) points of \(S\)
that span \(H\), such that
\[
  M=\sum_{a\in\supp(\pi)}\pi(a)aa^\top,
  \qquad
  \max_{a\in S}a^\top M^\dagger a\le r.
\]
For any \(m>0\), set \(n(a)=\lceil m\pi(a)\rceil\),
\(V=\sum_{a\in\supp(\pi)}n(a)aa^\top\), and
\(N=\sum_{a\in\supp(\pi)}n(a)\). Then
\begin{equation}
  N\le m+d^2,
  \qquad
  \max_{a\in S}a^\top V^\dagger a\le\frac rm.
  \label{eq:rounded-design}
\end{equation}
\end{lemma}

\begin{proof}
Apply the Kiefer--Wolfowitz theorem in orthonormal coordinates on
\(H\); see~\citet[Theorem~21.1 and Section~21.2, Note~6]{lattimore2020bandit}.
It gives a design with at most \(r(r+1)/2\le d^2\) support points,
with \(M\) positive definite on \(H\), and with
\(\max_{a\in S}a^\top M^\dagger a=r\).
Rounding each allocation upward adds less than one sample per support
point and can only increase the design matrix:
\[
  N\le m+|\supp(\pi)|\le m+d^2,
  \qquad V\succeq mM.
\]
Inverting the last inequality on \(H\) reverses its direction, so
\(a^\top V^\dagger a\le m^{-1}a^\top M^\dagger a\le r/m\)
for every \(a\in S\).
\end{proof}

\begin{lemma}[{Uniform prediction error, {\mdseries\citet[Chapter~20]{lattimore2020bandit}}}]
\label{lem:prediction}
Condition on the history at the start of a phase. Fix the entire
sample allocation, and
form the estimate from only that phase's observations
\(\widehat\theta=V^\dagger\sum_{s=1}^N x_sY_s\).
For every \(\delta\in(0,1)\), with conditional probability at least
\(1-\delta\),
\begin{equation}
  \sup_{a\in S}\bigl|\langle a,\widehat\theta-\theta\rangle\bigr|
  \le
  4\sqrt{\frac{r}{m}\left(r+\ln\frac1\delta\right)}.
  \label{eq:prediction}
\end{equation}
\end{lemma}

\end{document}